\documentclass{article}
\PassOptionsToPackage{numbers,compress}{natbib}
\usepackage[preprint]{neurips_2025}
\usepackage[utf8]{inputenc}
\usepackage[T1]{fontenc}
\usepackage{microtype}
\usepackage{amsmath,amssymb}
\usepackage{array}
\usepackage{booktabs}
\usepackage{tabularx}
\usepackage{enumitem}
\usepackage{xcolor}
\usepackage{colortbl}
\usepackage{graphicx}
\usepackage{float}
\usepackage{placeins}

\definecolor{nAccent}{HTML}{BB480B}
\definecolor{nInk}{HTML}{222222}
\definecolor{nMuted}{HTML}{6B5B4A}
\definecolor{nBorder}{HTML}{D6CFC0}
\definecolor{nBorderLight}{HTML}{EDE6DA}
\definecolor{nTint}{HTML}{F7F2EA}
\definecolor{nHeatLow}{HTML}{FAF1E6}
\definecolor{nFeature}{HTML}{FBF1E9}
\definecolor{nFeatureHead}{HTML}{F3E2D4}

\usepackage[font=small,labelfont={bf,color=nAccent},labelsep=period]{caption}
\usepackage[colorlinks=true,linkcolor=nAccent,citecolor=nAccent,urlcolor=nAccent]{hyperref}
\arrayrulecolor{nBorder}

\newcommand{\thead}[1]{\textbf{#1}}
\newcommand{\heatcell}[1]{\rule[-6pt]{0pt}{18pt}#1}
\newcommand{\heathead}[1]{\rule[-5pt]{0pt}{14pt}#1}

\newcommand{\rowrule}{\arrayrulecolor{nBorderLight}\specialrule{0.4pt}{3pt}{3pt}\arrayrulecolor{nBorder}}

\setlist{itemsep=2pt,topsep=3pt}
\newcommand{\code}[1]{\texttt{\small #1}}
\newcommand{\bench}{LeanExplore Bench}

\title{\bench: A Benchmark for Lean 4 Declaration Search}
\author{%
  Justin Asher$^{1}$\hspace{1.4em}Pietro Pellegrino$^{1,2}$ \\[1.2ex]
  \small\normalfont $^{1}$Project Numina \\[0.3ex]
  \small\normalfont $^{2}$University of Naples Federico II \\[0.8ex]
  \small\normalfont \texttt{justin@projectnumina.ai}\hspace{1.4em}\texttt{pietro@projectnumina.ai}
}

\begin{document}
\maketitle

\begin{abstract}
We present \bench, a benchmark for search engines that index Lean 4
declarations. It consists of 3,200 queries about Mathlib, split evenly across four types of query: names and keywords; natural language; formal statements and proof states; and questions derived from Lean Zulip threads. Every query is
paired with one or more Mathlib declarations that answer it. We report
scores for four hosted engines, a BM25 baseline, and Lumen, the development version of LeanExplore. Among the hosted engines, Lean Finder leads with an MRR@10 of 83.4, ahead of LeanSearch at 73.6, Octo Search at 67.0, and LeanExplore at 48.4. Lumen, which we designed on the benchmark's development split and which searches the descriptions that the query writer saw, scores 92.5. A query often has correct answers beyond the declaration it was written for, and counting them raises the scores of the hosted engines by 8 to 12 points. The dataset and the code
are public.\footnote{\raggedright Dataset (CC BY 4.0): \href{https://huggingface.co/datasets/project-numina/lean-explore-bench}{\nolinkurl{huggingface.co/datasets/project-numina/lean-explore-bench}}\\
\hspace*{1.8em}Code (Apache 2.0): \href{https://github.com/lean-explore/lean-explore-bench}{\nolinkurl{github.com/lean-explore/lean-explore-bench}}}
\end{abstract}

\section{Introduction}

The amount of mathematics written in Lean is growing at an extraordinary
rate, and much of the new work is produced with AI systems. In 2026 alone, Mathlib~\cite{mathlib2019} was joined
by formalizations of Fermat's Last Theorem~\cite{anthropic2026flt}, which
built on the Imperial College project~\cite{buzzard2024flt}, the Stacks
Project~\cite{axiom2026stacks}, sphere packing in dimensions 8 and
24~\cite{hariharan2026sphere,mathinc2026sphere}, and the Kakeya conjecture in
$\mathbb{R}^3$~\cite{cao2026fuse,numina2026kakeya}, along with Lean developments for claimed
proofs of Navier--Stokes blowup~\cite{openai2026navierstokes} and the Riemann
hypothesis~\cite{alpoge2026rh}. However, reusing any of it depends on the next person or agent being able to find the lemma they need.

Several search engines for Lean have appeared in recent years
(Table~\ref{tab:engines}). An engine is commonly evaluated by its authors on a
benchmark designed alongside it, so the numbers in their papers can be hard to compare. People and agents also search in quite different ways, such as by
name, in plain language,
with a Lean statement, or by pasting a proof state. An engine tuned on its own
traffic tends to reinforce what it already does well, because its users learn
what it handles best and adapt their searches to it. LeanExplore's own log is
consistent with this: formal statements and proof states are about 3\% of its
searches, and they are the queries it answers worst
(Section~\ref{sec:results}).

We built \bench\ so that it favours no one engine. Four types of query count
equally towards the score, whatever share of any engine's traffic they
represent. A query may have several correct answers, so we graded the engines'
own results rather than rely on a single labelled answer. Every answer is a
Mathlib declaration that already existed in January 2026, so an engine is not
penalized for an older index. The benchmark contains no query
from LeanExplore's users. Its queries are written from Mathlib declarations
and public Zulip threads, by language models except for the 160 name queries,
which a program produces.

We develop LeanExplore, one of the hosted engines we compare. Failure analysis on the development split guided the design of Lumen, its development version, and we report Lumen's scores beside those of the hosted engines (Section~\ref{sec:results}).

\begin{table}[!htb]
\centering\small
\caption{Search engines for Lean 4 declarations.}
\label{tab:engines}
\begin{tabular}{@{}lll@{}}
\toprule
\thead{Engine} & \thead{Searches by} & \thead{Released} \\
\midrule
Loogle~\cite{breitner2023loogle} & name and type pattern & August 2023 \\
\rowrule
Moogle~\cite{morph2023moogle} & meaning & October 2023, now offline \\
\rowrule
LeanSearch~\cite{gao2024leansearch,gao2026leansearchv2} & meaning & July 2024, v2 in May 2026 \\
\rowrule
Lean State Search~\cite{tao2025premise} & proof state & March 2025 \\
\rowrule
LeanExplore~\cite{asher2025leanexplore} & meaning and name & May 2025 \\
\rowrule
Lean Finder~\cite{lu2025leanfinder,lu2026leanfinderv2} & meaning and proof state & August 2025, V2 in October 2026 \\
\rowrule
LeanDex~\cite{liu2026numinaleanagent,numina2025leandex} & meaning, with a rewritten query & November 2025 \\
\rowrule
TheoremSearch~\cite{alexander2026theoremsearch} & meaning, over papers, later also Lean & February 2026 \\
\rowrule
Octo Search~\cite{axiomatic2026octo} & meaning, over any Lean project & August 2026 \\
\bottomrule
\end{tabular}
\end{table}

\section{Existing benchmarks}
\label{sec:existing}

Table~\ref{tab:existing} lists the query sets on which Lean search engines
have been evaluated so far.

\begin{table}[b]
\centering\small
\caption{Benchmarks for Lean declaration search. Lean Finder has five test
sets of 1,000 to 2,224 queries each, and two of them present the same 2,224
proof states, raw and with a description added.}
\label{tab:existing}
\begin{tabularx}{\linewidth}{@{}lrXl@{}}
\toprule
\thead{Benchmark} & \thead{Queries} & \thead{Query styles} & \thead{Answers per query} \\
\midrule
LeanSearch~\cite{gao2024leansearch} & 50 & description, \LaTeX, theorem name, Lean term & several, graded \\
\rowrule
MathlibQR~\cite{gao2026leansearchv2} & 946 & six styles written by experts for 200 declarations & one \\
\rowrule
Lean Finder~\cite{lu2025leanfinder} & 7,448 & informal statements, synthetic user queries, perturbed formal statements, proof states & one, or more for proof states \\
\rowrule
LeanExplore~\cite{asher2025leanexplore} & 300 & short topical queries & none \\
\rowrule
\bench\ (ours) & 3,200 & nine forms in four buckets, one of them derived from Zulip questions & one or more, graded \\
\bottomrule
\end{tabularx}
\end{table}

MathlibQR labels a single declaration for each query, as do the Lean Finder
sets outside their proof states. Mathlib often contains several declarations
that serve equally well, and an engine that returns one of the others is
marked wrong. On \bench, counting such answers raised the scores of the four hosted engines by 8 to 12 points (Section~\ref{sec:results}).

The sets also differ in size and coverage. The LeanSearch set has only 50
queries, and the LeanExplore set has no labelled answers, so a language model
ranked the engines instead. MathlibQR was written by experts and is the set
that recent engines report
on~\cite{gao2026leansearchv2,lu2026leanfinderv2}, but it has no proof states
and no queries from real use. The Lean Finder sets include proof states, taken
from existing Lean proofs, but were built by that engine's authors.

Finally, engines index Mathlib at different dates, and none can return a declaration that is not in its index. MathlibQR handles this by reporting on a
subset of 810 queries whose answers every compared system holds. We apply the
same idea to the whole benchmark.

\section{The benchmark}
\label{sec:benchmark}

\subsection{Queries}

We sort queries into forms according to how they are written. Eight forms
cover the queries that we write from a known target (Table~\ref{tab:forms}),
and questions taken from real discussions make a ninth. The forms are grouped
into four buckets of 800 queries each (Table~\ref{tab:buckets}).

The forms, and the typical length of a query in each, come from counts over
LeanExplore's search log, about 50,000 searches made between 29 September and
11 November 2026. To protect our users' privacy, we use the log only for these
counts. The buckets are weighted equally rather than by the log, which
reflects what LeanExplore's users have learned to send it.

\begin{table}[t]
\centering\small
\caption{The eight forms of a written query, with an example of each from the
benchmark.}
\label{tab:forms}
\begin{tabularx}{\linewidth}{@{}llX@{}}
\toprule
\thead{Form} & \thead{Definition} & \thead{Example} \\
\midrule
\code{name} & One Lean name & \code{Polynomial.Separable.of\_mul\_right} \\
\rowrule
\code{names} & Several Lean names & \code{IsOpen Set.singleton pure\_le\_nhds} \\
\rowrule
\code{names+keywords} & Names and other words & \code{Finsupp.prod} embedding domain support \\
\rowrule
\code{keywords} & Words, no function words & combine family affine maps into product space \\
\rowrule
\code{prose} & Natural language & tail of interleaving two infinite streams \\
\rowrule
\code{prose+names} & Natural language with names & prenex conversion of a \code{BoundedFormula} is prenex \\
\rowrule
\code{formal} & A Lean statement or pattern & \code{ManyOneEquiv u v $\to$ (ManyOneEquiv u w $\leftrightarrow$ ManyOneEquiv v w)} \\
\rowrule
\code{goal} & A proof state & \code{$\vdash$ WithBot.succ x = $\bot$ $\leftrightarrow$ x = $\bot$} \\
\bottomrule
\end{tabularx}
\end{table}

\begin{table}[!htb]
\centering\small
\caption{The four buckets of 800 queries each, with the median number of
words in a query and the mean number of declarations that answer a query
(Section~\ref{sec:answers}).}
\label{tab:buckets}
{\setlength{\tabcolsep}{4.5pt}\begin{tabular}{@{}llrr@{}}
\toprule
\thead{Bucket} & \thead{Made of} & \thead{Words} & \thead{Answers} \\
\midrule
Names and keywords & 160 \code{name}, 80 \code{names}, 240 \code{names+keywords}, 320 \code{keywords} & 6 & 1.5 \\
Natural language & 480 \code{prose}, 320 \code{prose+names} & 14 & 1.5 \\
Formal & 480 \code{formal}, 320 \code{goal} & 15 & 1.2 \\
Real questions & queries derived from Lean Zulip threads & 15 & 2.4 \\
\bottomrule
\end{tabular}}
\end{table}

\subsection{Answers}
\label{sec:answers}

A query can have several answers, because Mathlib often states one fact in
more than one declaration, and an engine is credited for returning any of
them. As in graded-relevance
evaluation~\cite{jarvelin2002cumulated}, each candidate declaration is graded
from 1 to 3. A grade of 3 means the declaration answers the query directly, 2
means it is useful after an obvious adaptation, and 1 means it is related but
not enough. The declarations graded 2 or 3 are the query's answers, and a
search result that is one of them is a hit.

Our corpus is Mathlib as of July 2026, and every answer must have the same
name and module in a January 2026 snapshot, which holds for 88\% of its
declarations. Without this restriction the benchmark would partly measure how
recently an engine was indexed. In an earlier build, for instance, LeanSearch
and Lean Finder found no answer to any query about a declaration added after
January 2026, although they answered 93\% and 95\% of the queries about older
ones.

Queries in the first three buckets usually have a single answer, while real
questions average 2.4 and have more than one in 68\% of cases
(Table~\ref{tab:buckets}). The targets also differ in kind from those of
MathlibQR (Table~\ref{tab:kinds}). Four in five of ours are theorems, close to
Mathlib as a whole, whereas MathlibQR draws 37\% of its targets from
structures, classes, and inductive types, which make up under 2\% of Mathlib.

\begin{table}[!htb]
\centering\small
\caption{Kind of the target declaration, as a share of targets, in \bench, in
MathlibQR, and in Mathlib as a whole.}
\label{tab:kinds}
\begin{tabular}{@{}lrrr@{}}
\toprule
\thead{Kind} & \thead{\bench} & \thead{MathlibQR} & \thead{Mathlib} \\
\midrule
Theorem & 80.5\% & 37.5\% & 71.4\% \\
Definition & 16.6\% & 13.0\% & 16.4\% \\
Instance & 1.1\% & 12.5\% & 10.8\% \\
Structure, class, or inductive type & 1.9\% & 37.0\% & 1.5\% \\
\bottomrule
\end{tabular}
\end{table}

\subsection{Construction}

\paragraph{Written queries.} Each query in the first three buckets is written
for a target declaration. We draw an area of Mathlib, such as
\code{Mathlib.Topology}, with probability proportional to the square root of
its size, and then a declaration uniformly within it, without repeats. A
target must be introduced by name in its own source and must not be
deprecated, which rules out structure fields, generated lemmas, and anonymous
instances. A language model sees the target and LeanExplore's description of
it and writes a query of a given form and length. Claude Opus 5.5 wrote 1,294 of
the queries and Claude Sonnet 5.5 wrote 946, of which Opus rewrote 322 on
review. The other 160 are the \code{name} queries, which a program produces
from the target's name, in full, without its leading namespaces, with spaces
for dots and underscores, with one typing error, or in lower case.

We keep a query only if it has the requested form, does not give away the
target's name or copy its docstring, and is accepted by a judge from a
different model family, GPT-6.1 Terra, which must grade the target 3 and find
the query specific to it. A rejected query is rewritten up to twice, and then
its target is replaced. Writing a query for a known target is the known-item
approach to building a test
collection~\cite{azzopardi2007simulated}. Collections built and judged with
language models have been found to rank systems much as human-built ones
do~\cite{rahmani2024synthetic,thomas2024llm}, although the practice has known
risks~\cite{faggioli2023perspectives}.

\paragraph{Real questions.} The fourth bucket comes from Lean Zulip threads in
which someone asks whether a result exists and a reply names a declaration. A
language model writes the search that the asker might have typed, the
declarations named in the replies become proposed answers, and we keep the
query if the judge grades at least one of them 2 or 3. For the 210 queries
from the channel ``Is there code for X?'', the writer had no access to the
replies. The other 590 come from an earlier collection that one of us made in
the same way, although for 38 of them the writer had seen the replies. The
needs in this bucket are real, but the wording is a model's, and no post or
author name is included.

\paragraph{Pooled answers.} A written query starts with one answer, its
target. To find others we
pooled~\cite{sparckjones1975pooling,voorhees2005trec} the first ten results of
LeanExplore, LeanSearch, Lean Finder, and Loogle, which searches by pattern
and is not among the engines we compare. Claude Opus 5.5 graded 20,141 candidates without knowing which engine had returned them or at
what rank, which added 1,551 answers to 984 queries. The results of Lumen and of Octo Search were later graded in the same way and
added 280 and 195 more, for a total of 2,026 pooled answers on 1,253 queries.
A result that an earlier round had rejected kept that grade. Each engine's list was graded only as far as its
first known answer. That is enough for the measures we report, which depend
only on the first hit, but not for measures that look past it, such as
nDCG@10, which are not robust to incomplete
judgments~\cite{buckley2004incomplete}. Pooling compares the pooled systems
reliably but can underrate a system that did not contribute to the
pool~\cite{zobel1998reliable,buckley2007bias}.

\subsection{Scoring}
\label{sec:scoring}

A fifth of each bucket, 640 queries in total, is set aside as a development
split. The other 2,560 form the test split, and nothing should be tuned on
them. Queries from the same thread fall in the same split.

To score an engine we keep its first ten results for each query, and a request
that fails counts as a miss. A query earns $1/n$, where $n$ is the position of
the first hit, or nothing if there is no hit. Averaging over a bucket gives
its mean reciprocal rank~\cite{voorhees1999trec8} (MRR@10), which we report as
a percentage. The benchmark score is the plain mean of the four bucket scores,
the equal weighting that BEIR~\cite{thakur2021beir} and
MTEB~\cite{muennighoff2023mteb} use across their datasets. We also report
Success@1, the share of queries whose first result is a hit. We do not lead
with Success@10 because the best engines are close to its ceiling, with Lean
Finder and LeanSearch at 92.6\% and 91.3\% overall.

Every score in the tables is followed by half the width of its 95\% bootstrap
interval, from 10,000 resamples of the queries, with each bucket resampled
separately for the benchmark score. For the difference between two engines we
resample the per-query differences. The intervals are at most $\pm 3.4$ points
for a bucket score and $\pm 1.5$ for a benchmark score.

A new engine may return correct declarations that nobody has graded, and these
count as misses, so its results should go through the same grading before its
score is compared with the others. In the repository, \code{leb score} scores
a run, and \code{leb-build pool} exports ungraded results for grading and adds
the grades back.

\section{Results}
\label{sec:results}

\paragraph{Setup.} We queried the hosted services of LeanExplore, LeanSearch, and Lean Finder
between 11 and 13 November 2026, and Octo Search on 28 November. We take the Lean Finder service to be running Lean Finder V2, which its
authors state is available there~\cite{lu2026leanfinderv2}, and queried its
default index, Mathlib v4.28.0. Octo Search was queried with its defaults, which search Lean core, Batteries, and Mathlib together at v4.37.0-rc1, without its optional reranker. As a baseline we ran BM25, with the usual parameters $k_1 = 1.2$ and $b = 0.75$, over the name, docstring, and first 1,500 characters of the source of every Mathlib declaration, with names also split into their parts and counted three times. We do not benchmark the other engines in Table~\ref{tab:engines}. Moogle is offline, Loogle searches by name and type pattern and served only to find answers, Lean State Search accepts only proof states, LeanDex rewrites the query and then searches with LeanExplore, and TheoremSearch is built mainly to search research papers. Table~\ref{tab:results} gives the scores.

\begin{table}[!htb]
\centering\small
\caption{MRR@10 on the test split, as percentages, each followed by half the
width of its 95\% bootstrap interval. Higher is better, and darker cells mark
higher scores. Each bucket has 640 test queries, and the benchmark score is
the mean of the four buckets. The first four columns are hosted services, and
Lumen, set apart in the last column, is the development version of
LeanExplore. BM25 results were not graded for new answers, so its scores are
lower bounds.}
\label{tab:results}
{\setlength{\tabcolsep}{0pt}\setlength{\arrayrulewidth}{2.5pt}\arrayrulecolor{white}
\begin{tabular}{p{3.3cm}*{5}{|>{\centering\arraybackslash}p{1.66cm}}!{\hspace{8pt}}>{\centering\arraybackslash}p{1.66cm}}
 & \heathead{Lean Finder} & \heathead{LeanSearch} & \heathead{Octo Search} & \heathead{LeanExplore} & \heathead{BM25} & \heathead{Lumen} \\
\hline
\heatcell{Names and keywords} & \cellcolor{nAccent!66!nHeatLow}\heatcell{\color{white}83.0{\scriptsize\,$\pm$\,2.5}} & \cellcolor{nAccent!53!nHeatLow}\heatcell{74.6{\scriptsize\,$\pm$\,2.8}} & \cellcolor{nAccent!46!nHeatLow}\heatcell{70.3{\scriptsize\,$\pm$\,2.9}} & \cellcolor{nAccent!41!nHeatLow}\heatcell{66.6{\scriptsize\,$\pm$\,2.9}} & \cellcolor{nAccent!15!nHeatLow}\heatcell{42.6{\scriptsize\,$\pm$\,3.3}} & \cellcolor{nAccent!87!nHeatLow}\heatcell{\color{white}94.0{\scriptsize\,$\pm$\,1.5}} \\
\hline
\heatcell{Natural language} & \cellcolor{nAccent!85!nHeatLow}\heatcell{\color{white}92.7{\scriptsize\,$\pm$\,1.6}} & \cellcolor{nAccent!65!nHeatLow}\heatcell{\color{white}82.5{\scriptsize\,$\pm$\,2.3}} & \cellcolor{nAccent!53!nHeatLow}\heatcell{75.2{\scriptsize\,$\pm$\,2.7}} & \cellcolor{nAccent!36!nHeatLow}\heatcell{63.2{\scriptsize\,$\pm$\,3.0}} & \cellcolor{nAccent!3!nHeatLow}\heatcell{21.8{\scriptsize\,$\pm$\,2.6}} & \cellcolor{nAccent!95!nHeatLow}\heatcell{\color{white}97.5{\scriptsize\,$\pm$\,1.0}} \\
\hline
\heatcell{Formal} & \cellcolor{nAccent!83!nHeatLow}\heatcell{\color{white}92.1{\scriptsize\,$\pm$\,1.8}} & \cellcolor{nAccent!60!nHeatLow}\heatcell{\color{white}79.5{\scriptsize\,$\pm$\,2.5}} & \cellcolor{nAccent!47!nHeatLow}\heatcell{70.9{\scriptsize\,$\pm$\,2.8}} & \cellcolor{nAccent!6!nHeatLow}\heatcell{27.6{\scriptsize\,$\pm$\,2.7}} & \cellcolor{nAccent!18!nHeatLow}\heatcell{46.4{\scriptsize\,$\pm$\,3.0}} & \cellcolor{nAccent!94!nHeatLow}\heatcell{\color{white}97.3{\scriptsize\,$\pm$\,1.1}} \\
\hline
\heatcell{Real questions} & \cellcolor{nAccent!40!nHeatLow}\heatcell{66.0{\scriptsize\,$\pm$\,3.3}} & \cellcolor{nAccent!30!nHeatLow}\heatcell{57.7{\scriptsize\,$\pm$\,3.3}} & \cellcolor{nAccent!23!nHeatLow}\heatcell{51.7{\scriptsize\,$\pm$\,3.4}} & \cellcolor{nAccent!11!nHeatLow}\heatcell{36.2{\scriptsize\,$\pm$\,3.3}} & \cellcolor{nAccent!1!nHeatLow}\heatcell{14.8{\scriptsize\,$\pm$\,2.4}} & \cellcolor{nAccent!63!nHeatLow}\heatcell{\color{white}81.2{\scriptsize\,$\pm$\,2.7}} \\
\hline
\heatcell{\textbf{Benchmark score}} & \cellcolor{nAccent!67!nHeatLow}\heatcell{\color{white}83.4{\scriptsize\,$\pm$\,1.2}} & \cellcolor{nAccent!51!nHeatLow}\heatcell{73.6{\scriptsize\,$\pm$\,1.4}} & \cellcolor{nAccent!41!nHeatLow}\heatcell{67.0{\scriptsize\,$\pm$\,1.5}} & \cellcolor{nAccent!20!nHeatLow}\heatcell{48.4{\scriptsize\,$\pm$\,1.5}} & \cellcolor{nAccent!8!nHeatLow}\heatcell{31.4{\scriptsize\,$\pm$\,1.4}} & \cellcolor{nAccent!84!nHeatLow}\heatcell{\color{white}92.5{\scriptsize\,$\pm$\,0.9}} \\
\end{tabular}}

\end{table}

\begin{figure}[b]
\centering
\includegraphics[width=\linewidth]{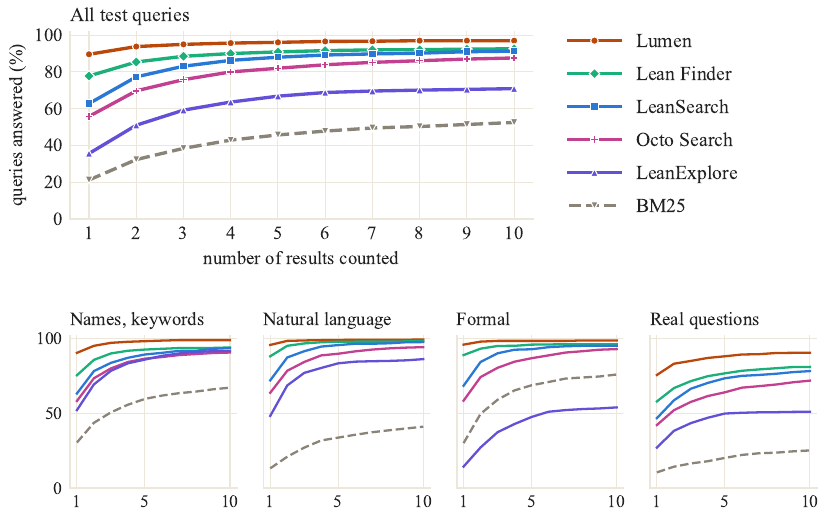}
\caption{Share of test queries with a correct answer within the first $k$
results, for all queries and for each bucket. Higher is better. The two leading hosted
engines are far apart on the first result and close together by the tenth.}
\label{fig:ranks}
\end{figure}

\paragraph{Overall ranking.} The four hosted engines finish in the same order in every bucket, with Lean
Finder first, then LeanSearch, Octo Search, and LeanExplore. Neighbouring engines are at least 3.7 points apart, and the 95\% interval of each difference excludes zero. The narrowest gap is Octo Search over LeanExplore on names and keywords, 3.7 points with an interval from 0.2 to 7.3.

\paragraph{Where engines struggle.} LeanExplore's weakest bucket is the formal one, where it falls behind even
BM25. It embeds a natural-language description of each
declaration and matches keywords against names only, so a Lean statement or a
proof state is never compared with the statement of a declaration. LeanExplore
also indexes libraries other than Mathlib and was queried without a library
filter. Restricting its results to Mathlib raises its Success@10 on the
development split by about two points.

Real questions are the hardest bucket for every other system. For 64 of the 640
test questions none of the hosted engines returns an answer, compared with 12
of the 1,920 written queries.

\paragraph{Effect of extra answers.} The answers we added by grading the
engines' own results (Section~\ref{sec:benchmark}) raised the scores but did
not change the ranking. Counting only the answers each query started with,
Lean Finder, LeanSearch, Octo Search, and LeanExplore score 72.7, 61.9, 56.0,
and 40.0, in the same order as with the full answer key. Octo Search was
graded last, when most of the extra answers it returns had already been
found, so only 2.3 of its 11.0-point gain came from grading its own results.

\paragraph{Ranking versus retrieval.} The two leading hosted engines differ in ranking rather than retrieval
(Figure~\ref{fig:ranks}). LeanSearch returns a correct answer in its first
ten results almost as often as Lean Finder, for 91.3\% of queries
against 92.6\%, but puts it first for only 62.8\% against 77.8\%. Octo Search shows the same pattern, with an answer in its first ten results
for 87.6\% of queries but in first place for 55.8\%. Between them the four
hosted engines answer 97.0\% of test queries, and 90.0\% of the real
questions.

\paragraph{Lumen.} The last column of each table is Lumen, the development version of LeanExplore, which we built with the benchmark. It embeds each declaration's name, statement, and description with Qwen3-Embedding-8B~\cite{zhang2025qwen3}, and takes the 1,000 nearest declarations and the first 1,000 from BM25 as candidates. LightGBM trees~\cite{ke2017lightgbm} rank them, Qwen3-Reranker-4B~\cite{zhang2025qwen3} scores about 135, and a second set of trees combines the two. Jev~1.14.0~\cite{openrouter2026jev,typesafe2026jev}, a proprietary model from TypeSafe called through OpenRouter, then reorders the first twenty. The trees were trained on 936 queries from earlier builds of the benchmark, none sharing a query or a target with it, and every design choice was made on the development split.

Each stage answers a failure we found there. The embedding alone left some answers outside its candidates, which the BM25 candidates recover. Trees limited to lexical signals stopped improving until the cross-encoder score was added. Lumen scores between 94.0 and 97.5 on the three written buckets and 81.2 on the real questions, 15.3 points ahead of Lean Finder. Lumen searches the same descriptions that the query writer saw, which may flatter it on the written buckets (Section~\ref{sec:limitations}). The real questions share no wording with those descriptions.

\begin{table}[t]
\centering\small
\caption{MRR@10 on the test split by form, as percentages, each followed by
half the width of its 95\% bootstrap interval. Higher is better. The best
score of a compared engine in each row is in bold, and Lumen is set apart in
the last column. BM25 scores are lower bounds.}
\label{tab:byform}
{\setlength{\tabcolsep}{2.6pt}\begin{tabular}{@{}lrrrrrr@{\hspace{1.1em}}r@{}}
\toprule
\thead{Form} & \thead{Queries} & \thead{Lean Finder} & \thead{LeanSearch} & \thead{Octo Search} & \thead{LeanExplore} & \thead{BM25} & \thead{Lumen} \\
\midrule
\code{name} & 128 & 67.8{\scriptsize\,$\pm$\,7.3} & \textbf{77.0}{\scriptsize\,$\pm$\,6.8} & 55.2{\scriptsize\,$\pm$\,7.6} & 73.9{\scriptsize\,$\pm$\,6.5} & 76.1{\scriptsize\,$\pm$\,6.5} & 93.1{\scriptsize\,$\pm$\,4.1} \\
\code{names} & 64 & \textbf{72.8}{\scriptsize\,$\pm$\,8.4} & 66.3{\scriptsize\,$\pm$\,8.3} & 68.2{\scriptsize\,$\pm$\,8.8} & 53.3{\scriptsize\,$\pm$\,9.0} & 45.0{\scriptsize\,$\pm$\,7.6} & 80.4{\scriptsize\,$\pm$\,7.2} \\
\code{names+keywords} & 192 & \textbf{88.0}{\scriptsize\,$\pm$\,3.7} & 73.2{\scriptsize\,$\pm$\,5.0} & 74.2{\scriptsize\,$\pm$\,4.8} & 61.7{\scriptsize\,$\pm$\,5.3} & 38.6{\scriptsize\,$\pm$\,5.3} & 96.1{\scriptsize\,$\pm$\,2.1} \\
\code{keywords} & 256 & \textbf{89.4}{\scriptsize\,$\pm$\,3.0} & 76.6{\scriptsize\,$\pm$\,4.0} & 75.5{\scriptsize\,$\pm$\,4.2} & 69.8{\scriptsize\,$\pm$\,4.4} & 28.3{\scriptsize\,$\pm$\,4.8} & 96.2{\scriptsize\,$\pm$\,1.8} \\
\code{prose} & 384 & \textbf{92.0}{\scriptsize\,$\pm$\,2.1} & 80.3{\scriptsize\,$\pm$\,3.1} & 72.8{\scriptsize\,$\pm$\,3.6} & 65.1{\scriptsize\,$\pm$\,3.9} & 17.7{\scriptsize\,$\pm$\,3.3} & 97.3{\scriptsize\,$\pm$\,1.2} \\
\code{prose+names} & 256 & \textbf{93.6}{\scriptsize\,$\pm$\,2.5} & 85.8{\scriptsize\,$\pm$\,3.3} & 78.8{\scriptsize\,$\pm$\,3.9} & 60.5{\scriptsize\,$\pm$\,4.8} & 27.9{\scriptsize\,$\pm$\,4.2} & 97.8{\scriptsize\,$\pm$\,1.6} \\
\code{formal} & 384 & \textbf{91.5}{\scriptsize\,$\pm$\,2.4} & 80.6{\scriptsize\,$\pm$\,3.2} & 71.5{\scriptsize\,$\pm$\,3.6} & 33.5{\scriptsize\,$\pm$\,3.8} & 50.7{\scriptsize\,$\pm$\,3.9} & 97.6{\scriptsize\,$\pm$\,1.2} \\
\code{goal} & 256 & \textbf{92.9}{\scriptsize\,$\pm$\,2.8} & 77.8{\scriptsize\,$\pm$\,3.9} & 70.0{\scriptsize\,$\pm$\,4.6} & 18.7{\scriptsize\,$\pm$\,3.3} & 39.9{\scriptsize\,$\pm$\,4.7} & 96.9{\scriptsize\,$\pm$\,2.0} \\
\code{question} & 640 & \textbf{66.0}{\scriptsize\,$\pm$\,3.2} & 57.7{\scriptsize\,$\pm$\,3.3} & 51.7{\scriptsize\,$\pm$\,3.4} & 36.2{\scriptsize\,$\pm$\,3.2} & 14.8{\scriptsize\,$\pm$\,2.4} & 81.2{\scriptsize\,$\pm$\,2.7} \\
\bottomrule
\end{tabular}}

\end{table}

\paragraph{Results by form.} The scores by form (Tables~\ref{tab:byform} and~\ref{tab:byformfirst}) show
weaknesses that an overall score hides. On the 128 queries that consist of a single name, Lean Finder scores below BM25, at 67.8 against 76.1, even though BM25's results were not graded for extra answers. The difference is 8.3 points, with a 95\% interval from 0.7 to 15.9. Octo Search is further behind on these queries, at 55.2.

\begin{table}[!htb]
\centering\small
\caption{Success@1 on the test split by form, the percentage of queries whose
first result is correct, each followed by half the width of its 95\% bootstrap
interval. Higher is better. The best score of a compared engine in each row is
in bold, and Lumen is set apart in the last column.}
\label{tab:byformfirst}
{\setlength{\tabcolsep}{2.6pt}\begin{tabular}{@{}lrrrrrr@{\hspace{1.1em}}r@{}}
\toprule
\thead{Form} & \thead{Queries} & \thead{Lean Finder} & \thead{LeanSearch} & \thead{Octo Search} & \thead{LeanExplore} & \thead{BM25} & \thead{Lumen} \\
\midrule
\code{name} & 128 & 60.2{\scriptsize\,$\pm$\,8.6} & \textbf{72.7}{\scriptsize\,$\pm$\,7.8} & 45.3{\scriptsize\,$\pm$\,8.6} & 64.8{\scriptsize\,$\pm$\,8.2} & 69.5{\scriptsize\,$\pm$\,7.8} & 91.4{\scriptsize\,$\pm$\,4.7} \\
\code{names} & 64 & \textbf{59.4}{\scriptsize\,$\pm$\,12.5} & 46.9{\scriptsize\,$\pm$\,12.5} & 54.7{\scriptsize\,$\pm$\,11.7} & 34.4{\scriptsize\,$\pm$\,11.7} & 18.8{\scriptsize\,$\pm$\,9.4} & 68.8{\scriptsize\,$\pm$\,10.9} \\
\code{names+keywords} & 192 & \textbf{81.8}{\scriptsize\,$\pm$\,5.5} & 61.5{\scriptsize\,$\pm$\,6.8} & 62.0{\scriptsize\,$\pm$\,6.8} & 44.8{\scriptsize\,$\pm$\,7.0} & 22.9{\scriptsize\,$\pm$\,6.0} & 93.2{\scriptsize\,$\pm$\,3.4} \\
\code{keywords} & 256 & \textbf{82.8}{\scriptsize\,$\pm$\,4.7} & 64.5{\scriptsize\,$\pm$\,5.9} & 63.3{\scriptsize\,$\pm$\,5.9} & 56.2{\scriptsize\,$\pm$\,6.1} & 19.9{\scriptsize\,$\pm$\,4.9} & 93.8{\scriptsize\,$\pm$\,2.9} \\
\code{prose} & 384 & \textbf{86.7}{\scriptsize\,$\pm$\,3.4} & 68.8{\scriptsize\,$\pm$\,4.8} & 61.5{\scriptsize\,$\pm$\,4.8} & 50.5{\scriptsize\,$\pm$\,5.1} & 12.2{\scriptsize\,$\pm$\,3.3} & 95.3{\scriptsize\,$\pm$\,2.1} \\
\code{prose+names} & 256 & \textbf{90.6}{\scriptsize\,$\pm$\,3.5} & 77.3{\scriptsize\,$\pm$\,5.1} & 67.6{\scriptsize\,$\pm$\,5.9} & 45.3{\scriptsize\,$\pm$\,6.2} & 14.8{\scriptsize\,$\pm$\,4.3} & 96.9{\scriptsize\,$\pm$\,2.1} \\
\code{formal} & 384 & \textbf{88.0}{\scriptsize\,$\pm$\,3.3} & 70.8{\scriptsize\,$\pm$\,4.6} & 59.1{\scriptsize\,$\pm$\,4.9} & 20.3{\scriptsize\,$\pm$\,4.0} & 34.4{\scriptsize\,$\pm$\,4.7} & 96.1{\scriptsize\,$\pm$\,2.0} \\
\code{goal} & 256 & \textbf{90.6}{\scriptsize\,$\pm$\,3.5} & 65.2{\scriptsize\,$\pm$\,5.9} & 57.8{\scriptsize\,$\pm$\,6.1} & 5.9{\scriptsize\,$\pm$\,2.9} & 23.8{\scriptsize\,$\pm$\,5.3} & 96.1{\scriptsize\,$\pm$\,2.3} \\
\code{question} & 640 & \textbf{58.1}{\scriptsize\,$\pm$\,3.8} & 46.9{\scriptsize\,$\pm$\,3.9} & 42.3{\scriptsize\,$\pm$\,3.8} & 27.2{\scriptsize\,$\pm$\,3.4} & 10.6{\scriptsize\,$\pm$\,2.3} & 75.8{\scriptsize\,$\pm$\,3.4} \\
\bottomrule
\end{tabular}}

\end{table}

\FloatBarrier
\section{Limitations}
\label{sec:limitations}

The queries and the grades were produced by language models and have not been reviewed by people. Each pooled candidate was graded once, by a single model. Extra answers were sought only among the results of six systems, so a correct declaration that none returned remains unlabelled.

The model that writes a query is shown LeanExplore's description of the target, so written queries may share wording with LeanExplore's index, a bias the real questions do not have. Those may instead favour Lean Finder, which modelled its synthetic training queries on 693 user discussions from Zulip and GitHub, including the channel ``Is there code for X?'', and drew preference data from Zulip queries as well~\cite{lu2025leanfinder}. Some of our threads may therefore be in its unreleased training data.

The written queries are somewhat longer than real searches, with a median of 14 words for prose against 11, and the benchmark has none of the one- and two-word queries that make up about an eighth of real keyword searches. Instances are 11\% of Mathlib but 1\% of the targets, since anonymous instances cannot be targets. Every query has an answer, and the benchmark covers Mathlib at a single date. Hosted engines also change, so each score describes a service only on the dates given.

The engines index different versions of Mathlib, and a declaration that an engine returns under a name our July 2026 corpus does not have counts as a miss, even if it is a correct declaration that was renamed or added later. On the test split this applies to 7.4\% of Octo Search's results, which come from the newest index, 7.0\% of LeanSearch's, and 3.9\% of Lean Finder's. For Octo Search, about a quarter of them are declarations from Lean core and Batteries, which it searches together with Mathlib. If every one of these results were counted as correct, Octo Search would score 72.6, still below LeanSearch at 73.6.

Lumen's last stage is a paid, proprietary model, so reproducing its scores requires access to that model for as long as its maker serves this version.

\section{Conclusion}

\bench\ gives Lean search engines a common test of 3,200 queries with graded
answers, spread evenly over four types of query. It separates the hosted
engines clearly, with benchmark scores of 83.4, 73.6, 67.0, and 48.4, even though
the best two are nearly tied on whether an answer appears in the first ten
results. The remaining difficulty lies in putting the right declaration first
and in the questions people actually ask, where the best hosted engine scores
66.0 and Lumen 81.2. The next step is a human check of a sample of the labels. The answer key will grow as more engines are graded against it, and we invite others to run theirs.

{\small
\setlength{\bibsep}{3pt plus 1pt}
\bibliographystyle{plainnat}
\bibliography{references}
}

\end{document}